\documentclass[conference]{IEEEtran}
\IEEEoverridecommandlockouts
\usepackage{cite}
\usepackage{amsmath,amssymb,amsfonts}
\usepackage{algorithmic}
\usepackage{graphicx}
\usepackage{textcomp}
\usepackage{xcolor}
\usepackage{graphicx}
\usepackage{subcaption}
\usepackage{booktabs}
\usepackage{multirow}

\def\BibTeX{{\rm B\kern-.05em{\sc i\kern-.025em b}\kern-.08emT\kern-.1667em\lower.7ex\hbox{E}\kern-.125emX}}
\graphicspath{ {./images/} }

\begin{document}

\title{An Efficient Autonomous Exploration Method based on Frontier and Space Division for Quadrotors\\
}

\author{\IEEEauthorblockN{1\textsuperscript{st} Zhaoqi Wang}
\IEEEauthorblockA{
\textit{State Key Laboratory of} \\
\textit{Intelligent Control and} \\
\textit{Decision of Complex Systems,} \\
\textit{School of Automation,} \\
\textit{Beijing Institute of Technology}\\
Beijing, China \\
3120220876@bit.edu.cn}

\and
\IEEEauthorblockN{2\textsuperscript{nd} Haoxiang Chen}
\IEEEauthorblockA{
\textit{State Key Laboratory of} \\
\textit{Intelligent Control and} \\
\textit{Decision of Complex Systems,} \\
\textit{School of Automation,} \\
\textit{Beijing Institute of Technology}\\
Beijing, China \\
3120220918@bit.edu.cn}

\and
\IEEEauthorblockN{3\textsuperscript{rd} Jinting Liu}
\IEEEauthorblockA{
\textit{State Key Laboratory of} \\
\textit{Intelligent Control and} \\
\textit{Decision of Complex Systems,} \\
\textit{School of Automation,} \\
\textit{Beijing Institute of Technology}\\
Beijing, China \\
3220215135@bit.edu.cn}

\and
\IEEEauthorblockN{4\textsuperscript{th} Kang Hu}
\IEEEauthorblockA{
\textit{State Key Laboratory of} \\
\textit{Intelligent Control and} \\
\textit{Decision of Complex Systems,} \\
\textit{School of Automation,} \\
\textit{Beijing Institute of Technology}\\
Beijing, China \\
3120215456@bit.edu.cn}
}

\maketitle

%
%

\begin{abstract}
The one of essential requirements for autonomous exploration is efficiency, but the performance of existing methods is not 
satisfactory for unreasonable paths, especially in complex, cluttered, and large-scale environments.
To improve the efficiency of autonomous exploration, this paper proposes an efficient method that considers the coverage path 
to get the next division by dividing the entire exploration space into several uniform divisions, and the quadrotors will take 
the corresponding corner division from the next division as the target region for exploration path planning to get the 
best next viewpoint until there is no frontier cluster in the environment.
The extensive simulation experiments demonstrate that the proposed method improves exploration efficiency by 5\%-15\% 
compared to three classic and mainstream methods in most scenarios.
\end{abstract}


%
%

\section{Introduction}
Autonomous exploration of aerial robots has been a popular application in recent years, for robots can access areas 
that are difficult or dangerous for humans to reach, besides they can also replace humans in exploring and gathering 
the prior information of unknown environments which will be fundamental or convenient for following tasks, such as 
rescue, target search, construction inspection, or 3D reconstruction.


Various rapid exploration methods have been proposed in recent years and some mainstream exploration planners 
are performing very well. Like Zhou et al. propose method [16] which plan a global tour to visit all viewpoints 
by solving the Asymmetric Travel Salesman Problem (ATSP).
This method although improves efficiency of exploration to a certain extent, it lacks the guidance of global information, 
causing moving back and forth at times. 
Based on [16], Zhou et al. extend it to efficient multi-quadrotors exploration [17]. In terms of single drone exploration, 
the method will first plan the coverage path to get next grid as the global guidance by dividing entire exploration 
space into hgrids, and planner will take next grid and chosen viewponts into exploration path planning.
However, when planning the coverage path, it only considers flight-level cost without space-level cost. 
Thus, it usually generates not the most reasonable tour, probably resulting in sub-optimal global guidance and 
some regions not being fully explored.

Motivated by the facts above, this paper proposes a method that plans the exploration path guided by division-based 
coverage path to support efficient aerial robot exploration in large-scale and cluttered environments.
It aims to modify the coverage path by introducing space-level cost to improve the global optimality for exploration 
and make each region fully explored as early as possible. 

In the proposed method, the entire exploration space will be first divided into several uniform divisions which 
will be updated dynamically, meanwhile, there will generate viewpoints based on efficient incremental method [16].
Next, considering the activated divisions with flight-level and space-level costs, exploration planner will plan the 
coverage path to get the best next division by soloving the ATSP.
Finally, exploration path planning will use corner division corresponding to next division as the target region 
to plan the exploration path to get the best next viewpoint by solving the ATSP again.
Besides, in order to ensure flight safety and exploration continuity, there will merge some divisions to extend 
chosen regions during the exploration.
We evaluate the proposed method through extensive simulation experiments, the results demonstrate that it 
outperforms the classic and mainstream methods in terms of exploration efficiency.
To sum up, the contributions of this paper are summarized as follows:

1) We propose the coverage path planning by dividing the entire exploration space into several uniform divisions 
and introducing the space-level costs into consideration to get the next division. Besides, the status and data 
of divisions will be updated dynamically to provide global information for next exploration planning.

2) Based on the next division, we modify the exploration path planning that combines division merging and global 
guidance to find an efficient tour visiting chosen viewpoints and fully explore each region as early as possible.

3) Extensive simulation experiments are demonstrated that the proposed method outperforms the three classic and 
mainstream methods regarding exploration time and flight distance.

%
%

\begin{figure}
    \hfill
    \includegraphics[width=0.95\linewidth,height=5.5cm]{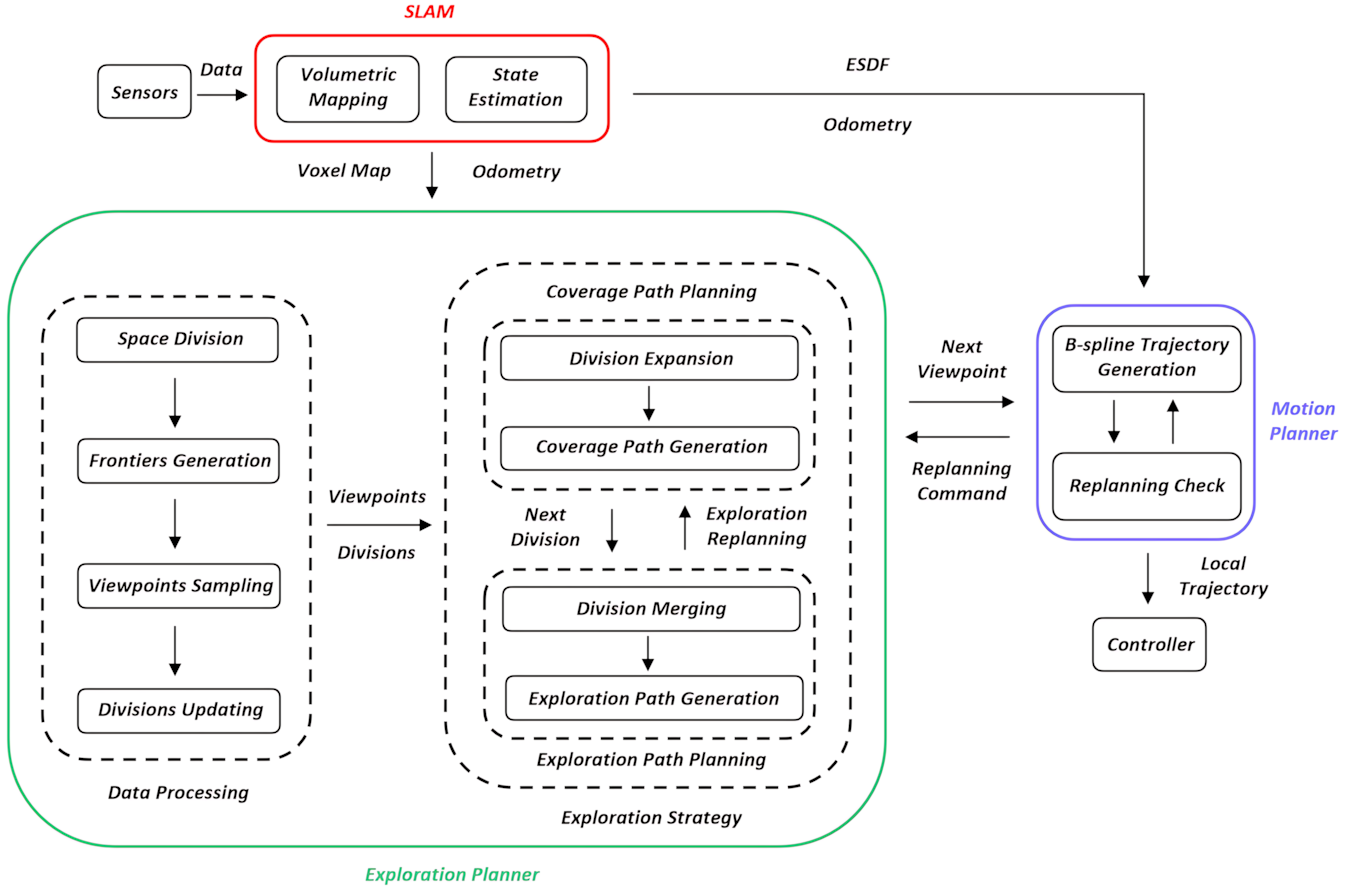}
    \vspace{0.2cm}
    \caption{Overview of the proposed system framework. The framework includes three modules: SLAM, Exploration Planner,
    and Motion Planner. The exploration planner consists of two parts: Data Processing and Exploration Strategy.
    The former provides fundamental exploration data for next exploration planning.
    The latter successively plans the coverage path and exploration path to get the next viewpoint.}
    \label{fig:Framework} 
\end{figure}

\section{Realted Work}
Autonomous exploration has been an active area of research in recent years, there are various exploration methods 
which can divided into sampling-based methods, frontier-based methods and hybrid-based methods. 
Besides, advanced methods will consider the global information to improve the efficiency of exploration.

\subsection{Sampling-based}
The sampling-based methods usually span an RRT [10] in the free space, and the exploration planner will evaluate the 
information gain of each branch in the RRT and select the node in the chosen branch with the highest information gain to move.
The information gain is mainly the coverage of unknown region, which counts the number of unknown voxels that 
fall in the sensor FoV and are not occluded by occupied voxels by ray-casting.
This method is first proposed in [1], namely Next-Best-View Planner (NBVP), it will select the best node and update the RRT 
when robot reaches the next target. Based on NBVP, there are various improved methods. 
In Augmented NBVP [2], it uses a history of exploration potential as seeds to boost the RRT planning performance 
and maximizes the local sample gain by computing optimal orientation to increase the sampling efficiency.
In GBP [3], it will construct a topological global map during the local exploration. The exploration planner will find a path 
from the global map and guide the robot return to unexplored region when the local region is fully explored.  
In MBP [4], it will generate motion-primitives to construct RRT and select the best trajectory for robot to execute.

\subsection{Frontier-based}
The frontier-based methods define the boundary between the free and unknown space as the frontiers, and the exploration planner 
will compute the cost for each frontier and choose the frontiers with minimum cost as the next viewpoint.
This method is first proposed by [5, 6] which choose the closest from current position frontiers as the next viewpoint.
In [7], it utilizes the OctoMap [11] to represent the environment and proposes the computationally efficient surface frontiers
rather than free-space frontiers to actively map the object surfaces.
In [8], it selects the frontiers which in the sensor FoV and minimizing the velocity change 
to make aerial robot keep high-speed flight. 
In [9], it adds the robot heading direction and rotation into cost to maintain robot's orientation 
for more efficient exploration.

\subsection{Hybrid-based with Global Consideration}
However, only using the frontiers is too coarse to do fine-grained decision making, 
meanwhile, only using the RRT can't guarantee to cover the entire space resulting in incompleted exploration. 
Besides, most of past methods adopt the greedy strategy. This strategy can reduce computational consumption and achieve 
the local optimum of exploration, but it usually performs inefficiently in the large-scale and cluttered environments. 
Because greedy exploration only considers current best choice without global optimality which leads to the omission of 
some unknown regions, causing repeated exploration paths.

To further improve the exploration efficiency, there are some hybrid-based methods with global consideration are proposed.
[12] utilizes the NBVP [1] for local exploration and frontier-based approach for global exploration.
[13, 14] first plan a global path through all subspaces, then plan a exploration path by soloving TSP to visit 
all viewpoints which sampled with surfaces in local subspace.
[15] incorporates two planning stages that exploration stage develops a local RRT in the free space of the environment 
and relocation stage maintains a global graph through the mapped environment.
[16] proposes a method that plans a global tour to visit all viewpoints that are sampled at the average position of 
each frontier by solving the ATSP.
[17] extends [16] by integrating a global coverage path with hgrids to achieve efficient multi-quadrotors exploration.
In terms of single exploration, this method considers the next grid as the global guidance by dividing entire exploration space 
and provides next grid to exploration path planning.
In [18]-[20], they further improve the data processing and exploration strategy of [16] and the results of experiments
indicate they have higher exploration efficiency.

In the proposed method, we further improve [16, 17] by introducing space division and space-level costs into 
coverage path planning and modifying the exploration path planning with corresponding corner divisions as the 
target region and division merging.
We compare our method with the three classic and mainstream methods: Greedy strategy based on FIS [5], FUEL [16], RACER [17].

%
%

\section{Proposed Method}
The overview of framework for proposed method is shown in Fig. 1, including: 
1) Frontier clusters and viewpoints incremental generation (Sec. III-A);
2) Coverage path planning (Sec. III-B);
3) Exploration path planning (Sec. III-C); 
4) Local trajectory generation and replanning check (Sec. III-D).

\subsection{Frontiers Clusters and Viewpoints Generation}
Following [5], the proposed method adopts the occupied voxels map as the map representation, in which voxels have three 
statuses: Free, Unknown, and Occupied. These voxels will be continuously updated with new measurements of the sensor.

Further more, the proposed method based on [16] incrementally generates frontiers clusters and viewpoints.
As for viewpoints generation, there will uniformly sample some points $p$ in the free space of the cylindrical 
coordinate system whose origin is the center of the frontiers cluster and determine the optimal yaw angle $\xi$ 
using a yaw optimization method similar to [2].
Next, these viewpoints will be sorted with their coverage number and saved in each frontiers cluster, 
and the viewpoint with the highest coverage number is the top viewpoint.
To represent these viewpoints in the frontiers cluster $F_i$, the viewpoints set is defined as 
$vp_i = \{q_{i,1}, q_{i,2},..., q_{i,n_{i}}\}$ where $q_{i,j} = (p_{i,j}, \xi_{i,j})$. 
To simplify the description, the top viewpoint of frontiers cluster $F_i$ is defined as $q_i$.
The aforementioned process is shown in Fig. 2 and more details can be found in [16].

\begin{figure}
    \centering
    \includegraphics[width=0.7\linewidth,keepaspectratio]{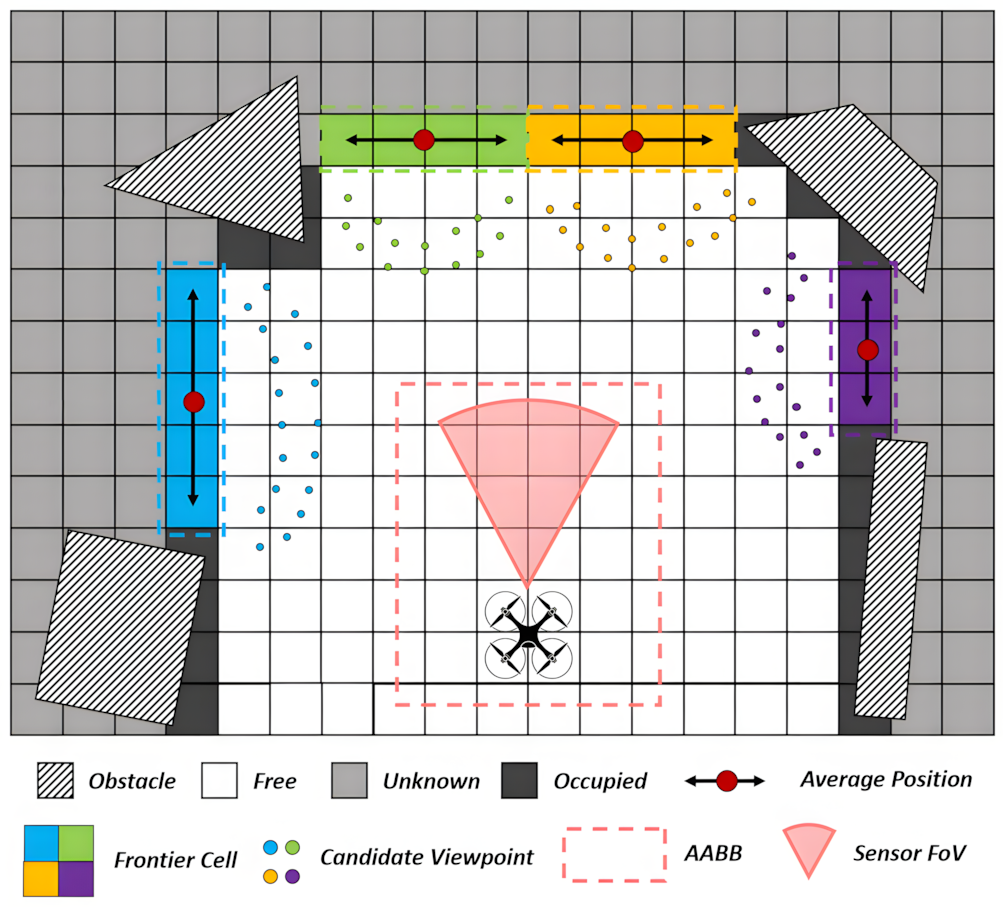}
    \caption{Frontiers clusters and viewpoints incremental generation. The frontiers cluster updates when its axis-aligned 
    bounding box intersects with the updated region, and viewpoints are sampled at the average position of the cluster.}
    \label{fig:FIS} 
\end{figure}

\subsection{Space Division}

\textbf{1) Division Data:}
To efficiently cover each region of the environment, the entire exploration space is first divided into several uniform divisions 
with the sensing depth (The size is set as 5.0m in this work), and each division contains its own data 
including IDs, AABB, Costs, FIS, Voxels, and Status. 

The IDs have three types: own ID, IDs of 8-expanded neighbor divisions, and ID of the corresponding 
corner division located at one of the corner regions of exploration space. 
The costs include own boundary cost and connection costs to other divisions. 
The frontiers are some FIS whose average positions of corresponding frontiers clusters are inside the division.
The voxels have two vectors of Free and Unknown voxels which each voexl is inside the division, and their own centers.  
The status is the key to the next exploration planning for one division and it has three types: 
Spare, Activated, and Explored. The data of one division are listed in Table I.

\begin{table}[t]
    \centering
    \caption{Data Contained by One Division} 
    \renewcommand{\arraystretch}{1.2} 
    
    \begin{tabular}{cc} 
        \toprule[0.5pt]
        \toprule[0.5pt]
        \textbf{Data}  &\textbf{Explanation} \\
        \cmidrule[0.5pt]{1-2}
        IDs         & Own ID, 8-expanded neighbors' IDs, corner division's ID \\
        AABB        & Axis-aligned bounding box of division \\
        Costs       & Boundary cost and connection costs to other divisions \\
        FIS         & FIS whose average position is inside the division \\
        Voxels      & Vectors of Free and Unknown voxels, and their own centers \\
        Status      & The current exploration status of division \\
        \bottomrule[0.5pt]
        \bottomrule[0.5pt]
    \end{tabular}

\end{table}

\textbf{2) Status Explanation:}
The status of division has three types: Spare, Activated, and Explored. 
The spare divisions set $\mathcal{D}^S$ includes regions that have not been activated and are waiting for expansion. 
The activated divisions set $\mathcal{D}^A$ includes regions that are the candidates for coverage path planning. 
The explored divisions set $\mathcal{D}^E$ includes regions that have been explored before but may still exist frontiers clusters.
The detailed demonstration is shown in Fig. 3.


\subsection{Coverage Path Planning}
Inspired by [22, 23], the evaluation criteria of coverage path planning is the fewer back-and-forth maneuvers, 
the higher the efficiency.
One of the optimal coverage paths is followed by a spiral-filling path that spirals from the boundary 
to the center of the entire space. 
The proposed method adopts this type of coverage path that ensures the overlaps of acutal exploration 
path as few as possible to improve the efficiency of exploration. 
The detailed process is shown in Fig. 3 (a).

\textbf{1) Division Expansion:}
At the beginning, the statuses of all divisions are set to Spare, meanwhile, original division $D_{ori}$ is 
picked by initial position and set to Explored. 
Then, the 8-expanded neighbors of Explored divisions $\mathcal{D}^E$ in Spare will switch to Activated, 
and coverage path planning will take activated divisions $\mathcal{D}^A$ into planning to get the next division
as the target region for exploration path planning. 

When the next division $D_{next}$ is fully explored, $D_{next}$ will switch to Explored and replace 
the original division $D_{ori}$. After that, the exploration planner will expand new divisions and replan 
the coverage path until there is no frontiers cluster.

\begin{figure}
  \centering
  \includegraphics[width=0.95\linewidth,height=9cm]{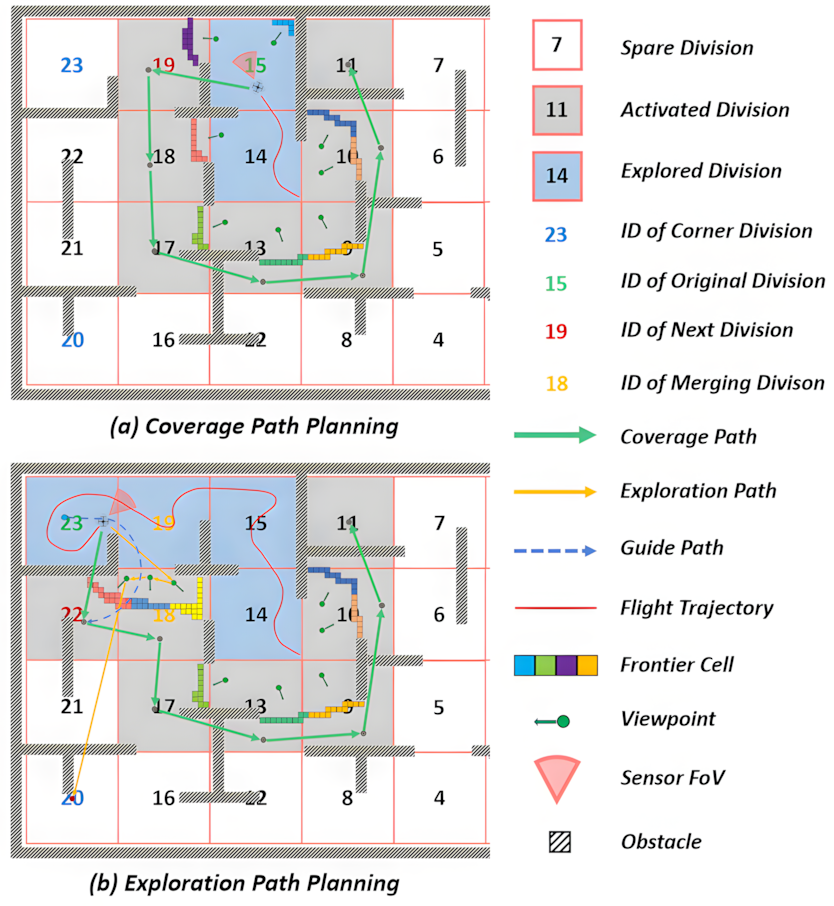}
  \caption{Exploration Strategy: Coverage Path Planning and Exploration Path Planning.}
  \label{fig:CPEP} 
\end{figure}

\textbf{2) Coverage Path Generation:}
The coverage path planning is to find an openloop tour starting from current position $p_{0}$ and passing through 
activated divisions $\mathcal{D}^A$, and the first division of the coverage path will serve as the next division $D_{next}$.
Similar to [16], we formulate the problem as the ATSP and solve it with the LKH solver [24].

Supposing there are $N_{\mathcal{D}^A}$ activated divisions, we define the square matrix 
$\textbf{M}_{cover} \in \mathbb{R}^{(N_{\mathcal{D}^A} + 1) \times (N_{\mathcal{D}^A} + 1)}$ which has the form:
\begin{equation}
    \textbf{M}_{cover} = \begin{bmatrix} 
                            0           & \textbf{C}_{p_0,A} \\ 
                            \textbf{0}  & \textbf{C}_A 
                         \end{bmatrix} 
\end{equation}
    
$\textbf{C}_{p_0,A}$ is the $1 \times N_{\mathcal{D}^A}$ block that corresponds to the costs from $p_0$ 
to each activated division, and it is defined as:
\begin{equation}
    \textbf{C}_{p_0,A}(1, k) = \lambda_t c_t(p_0,D_{k}^{A}) + \lambda_b c_b(D_{k}^{A}), k \in [1, N_{\mathcal{D}^A}]
\end{equation}

Here, $c_t(p_0,D_{k}^{A})$ is time cost that represents Euclidean distance from current position $p_0$ to 
each unknown center of activated division. $c_b(D_{k}^{A})$ is the boundary cost that represents the boundary property 
of activated divisions $D^A$ to make the coverage path follow the spiral-filling path as possible, and it is defined as:
\begin{equation}
    c_b(D_{k}^{A}) = dist_{corner}(D_{k}^{A}) + dist_{box}(D_{k}^{A}), k \in [1, N_{\mathcal{D}^A}]
\end{equation}

The $dist_{corner}$ and $dist_{box}$ are the minimum distance from the geometry center of division to 
the corner point and box boundary of exploration space, respectively.

$\textbf{C}_A$ is the $N_{D^A} \times N_{D^A}$ block that corresponds to the costs between 
two activated divisions, and it is defined as:
\begin{equation}
    \textbf{C}_A(i, j) = Norm(D_{i}^{A}, D_{j}^{A}), \quad i,j \in [1, N_{\mathcal{D}^A}]
\end{equation}

Here, $Norm(D_{i}^{A}, D_{j}^{A})$ represents the Euclidean distance between two activated divisions.

\subsection{Explortion Path Planning}

\textbf{1) Division Merging:}
After the coverage path planning, the $D_{ori}$ and $D_{next}$ are inserted into chosen divisions set $\mathcal{D}^{Chosen}$ 
and the viewpoints from frontiers clusters whose average positions are inside chosen divisions are picked by 
exploration path planning to formulate the ATSP. Only when $D_{next}$ is fully explored, there will trigger new 
coverage path planning. 
However, if just use $D_{ori}$ and $D_{next}$ two divisions as chosen divisions, they can't ensure the flight safety 
and the exploration continuity for the potential lack of candidate viewpoints. Thus, we adopt method that generates 
guide path to merge new divisions into $\mathcal{D}^{Chosen}$. 

When there is no frontires cluster in the chosen divisions, the planner will generate trajectory from valid center 
of $D_{ori}$ to valid center of $D_{next}$ with optimization and extract the guide path from the trajectory. 
The valid center is the unoccupied center voxel generated in the free voxels and unknown voxels with larger number using 
Kd-tree algorithm. The division which in the intersections of 8-expanded neighbors of $D_{ori}$ and $D_{next}$ 
as well as contains waypoints of the guide path will be inserted into the set $\mathcal{D}^{Chosen}$. 
The detailed process is shown in Fig. 3 (b).

\textbf{2) Exploration Path Generation:}
To make actual exploration path follow the spiral-filling path as possible further, the planner gets the 
corner division $D_{corner}$ from the $D_{next}$ to be the target region for exploration path planning, and 
the planning will find an openloop tour starting from current position and passing through viewpoints in 
the chosen divisions to reach the center of corner division. 
Similar to coverage path planning, we also formulate the problem as the ATSP and solve it to get the bset next viewpoint.
The detailed process is shown in Fig. 3 (b)

Supposing there are $N_{q}$ chosen top viewpoints of frontiers clusters in the chosen divisions, as well as the 
virtual depot, the current state $q_0 \in \{p_0, v_0, \xi_0\}$, and the center of corner division ${p}_{cor}$, 
we define the square matrix $\textbf{M}_{expl} \in \mathbb{R}^{(N_{q} + 3) \times (N_{q} + 3)}$ which has the form:
\begin{equation}
    \textbf{M}_{expl} = \begin{bmatrix} 
                        0           & -C_{inf}               & \textbf{0}           & 0 \\ 
                        0           & 0                      & \textbf{C}_{q_0,q}   & 0 \\ 
                        \textbf{0}  & \textbf{C}_{q_0,q}^T   & \textbf{C}_{q}       & \textbf{C}_{q,cor}^T \\ 
                        -C_{inf}    & 0                      & \textbf{C}_{q,cor}   & 0 
                        \end{bmatrix} 
\end{equation}

$-C_{inf}$ is a large negative scalar that ensures the virtual depot can connect the current position $p_0$ and 
the center of corner division $p_{cor}$ indirectly to make the exploration path tend to reach the next corner of space.

$\textbf{C}_{q_0,q}$ is the $1 \times N_{q}$ block that corresponds to the costs from current state $q_0$ to 
each chosen top viewpoint and $\textbf{C}_{q}$ is the $N_{q} \times N_{q}$ block that corresponds to 
the costs between two chosen top viewpoints. 
They are both defined with time lower bound $t_{lb}(q_i, q_j)$ that are similar to [16]:

\begin{equation}
  t_{lb}(q_i, q_j) = \max \{ \frac{Len(P(p_i, p_j))}{v_{max}}, \frac{\Delta(\xi_i, \xi_j)}{\dot \xi_{max}} \},
                     i,j \in [0, N_{q}]
\end{equation}

Here, $Len(P(p_i, p_j)$ is the length of collision-free path between $p_i$ and $p_j$ found by A* algorithm.
$\Delta(\xi_i, \xi_j)$ is the abosolute value of yaw difference limited in the $[0,2\pi]$ which denotes as 
$\min(\left| \xi_i - \xi_j \right|, 2\pi - \left| \xi_i - \xi_j \right|)$. 
$v_{max}$ and $\dot \xi_{max}$ are the maximum velocity and angular rate of yaw, respectively.

$\textbf{C}_{q,cor}$ is the $1 \times N_{q}$ block that corresponds to the costs from each chosen top viewpoint $p_i$ 
to the center of corner division $p_{cor}$.
The $p_{cor}$ is determined by the property of next division. 
When $D_{next}$ is not the corner division, the $p_{cor}$ is the geometry center of its corresponding corner division, 
meanwhile, when $D_{next}$ is the corner division, the $p_{cor}$ is the center of one of its neighbor corner division 
that has not been explored. 
Intuitively, $\textbf{C}_{q,cor}$ is defined as the Euclidean distance between each chosen top viewpoint $q_i$ 
and next center $p_{cor}$.

\subsection{Motion Planning}

\textbf{1) Trajectory Generation:}
The proposed method continues to use the planner [21] in [16] to generate local trajectory to reach the next viewpoint.
Firstly, it searches a minimum-time kinodynamic path as an initial solution in the discretized control space.
Then, the initial solution will be optimized in terms of safety, smoothness and dynamic feasibility as the 
representation of B-spline and get the optimal local trajectory. 
To achieve the safety and dynamic feasibility, the planner gets the gradient information from the Euclidean Signed 
Distance Field (ESDF) and dynamic constraints, and utilizes the convex hull and derivative property of B-spline.
Finally, an iterative time adjustment method is proposed to avoid constraining conservatively and further ensures the
dynamic feasibility of local trajectory.

\textbf{2) Replanning Check:}
The replanning has two types: exploration replanning and motion replanning. 
The exploration replanning will be triggered when the next division is fully explored, 
that is, there are no frontiers inside.
The motion replanning will be triggered in four cases: the trajectory collides with newly sensed obstacles, 
the trajectory is fully executed, the next frontiers cluster is covered, or trigger the periodic call.

\begin{figure}
    \centering
    \begin{subfigure}{0.33\linewidth}
      \includegraphics[height=1.6cm,width=\linewidth]{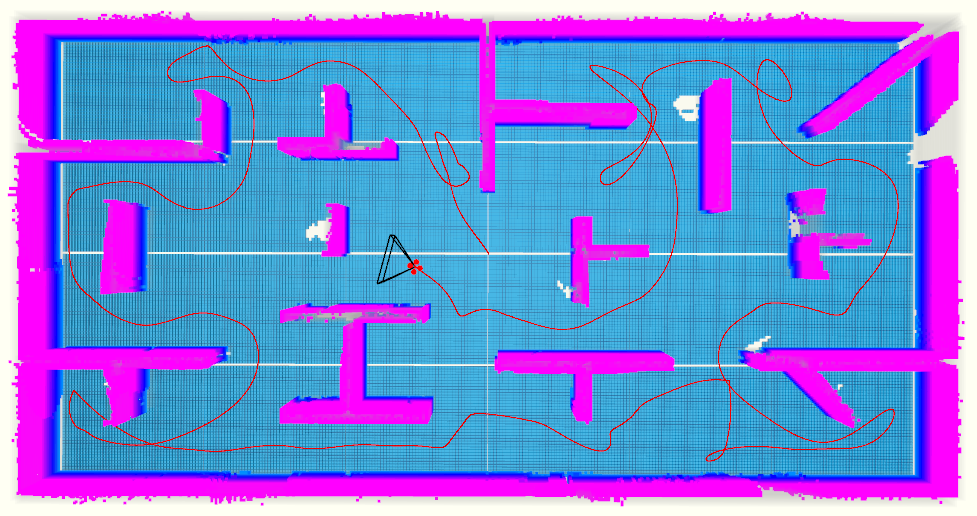}
      \caption{Office1}
      \label{office1}
    \end{subfigure}
    \hfill
    \begin{subfigure}{0.24\linewidth}
      \includegraphics[height=2cm,width=\linewidth]{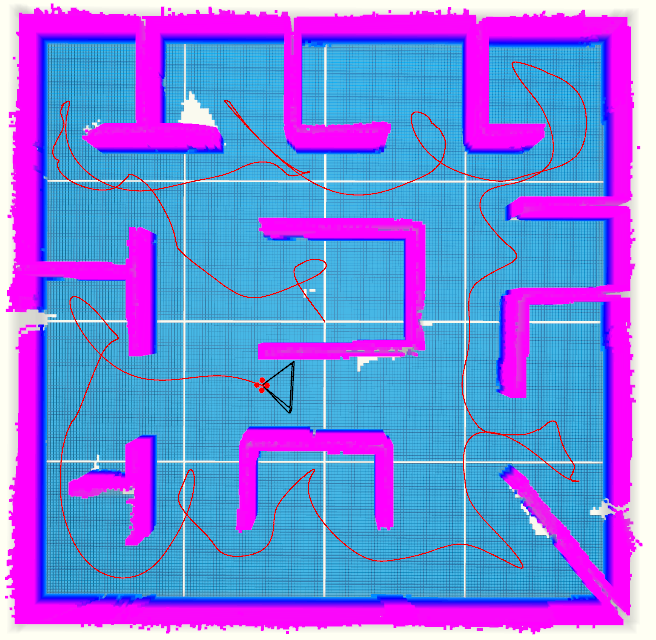}
      \caption{Office2}
      \label{office2}
    \end{subfigure}
    \hfill
    \begin{subfigure}{0.33\linewidth}
      \includegraphics[height=2cm,width=\linewidth]{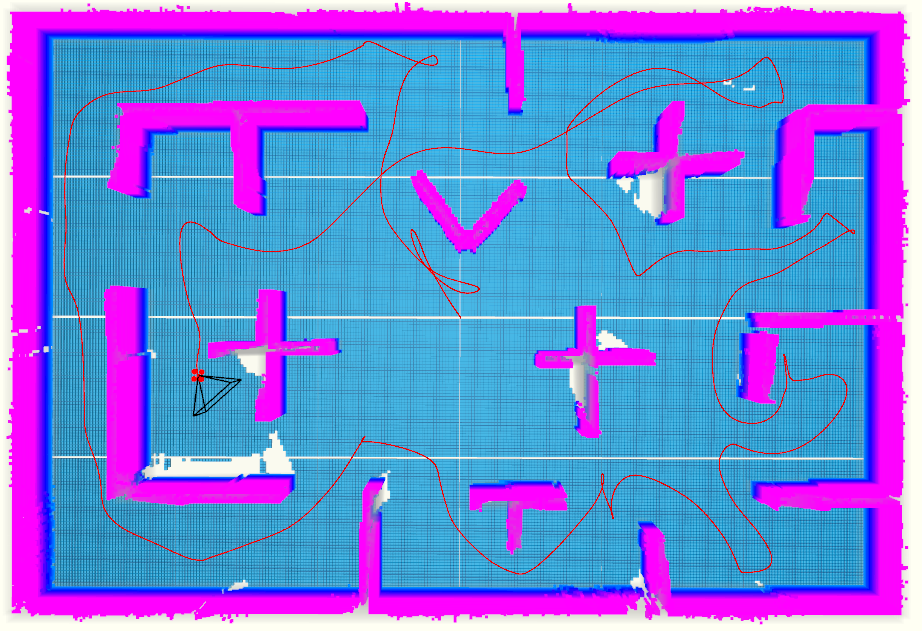}
      \caption{Office3}
      \label{office3}
    \end{subfigure}

    \vspace{0.3cm}

    \begin{subfigure}{0.85\linewidth}
      \includegraphics[height=3.5cm,width=\linewidth]{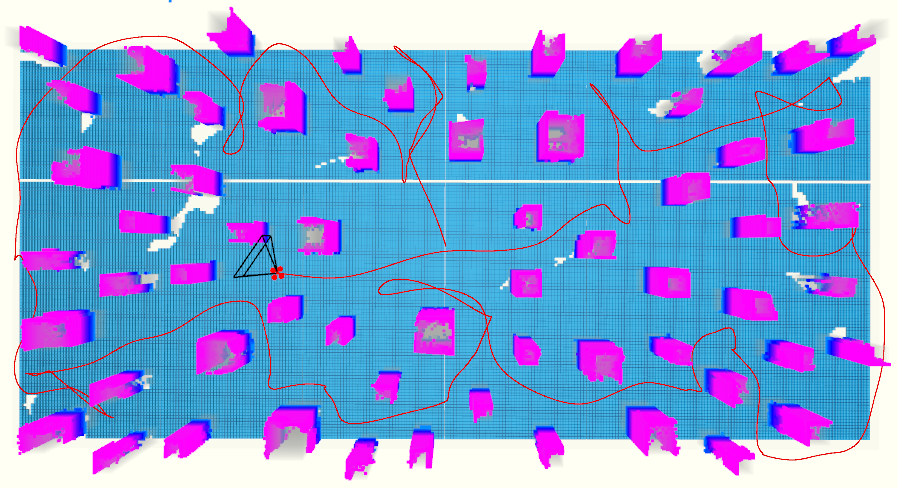}
      \caption{Pillar Forest}
      \label{pillar}
    \end{subfigure}

    \caption{The exploration process of the proposed method in the simulation maps. 
    (a) Office1 with the area of $30\times16\times2m^3$.
    (b) Office2 with the area of $20\times20\times2m^3$. 
    (c) Office3 with the area of $30\times20\times2m^3$.
    (d) Pillar Forest with the area of $30\times14\times2m^3$.}
    \label{fig:simulation_maps}
\end{figure}

%
%

\section{Experiments}
In this section, we validate the performance of our proposed method in four complex and cluttered maps by 
comparing it with three classic and mainstream methods: Greedy strategy based on FIS [5], FUEL [16], and RACER [17].
The simulation maps provided by FUEL are shown in Fig. 4 and all experiments are conducted on a computer with 
Intel Core i7-10750H, GeForce RTX 1650 Ti 4G and 16GB memory.

\begin{table}
  \centering
  \caption{Exploration Results of Simulations} 
  \renewcommand{\arraystretch}{1.2} 
  \setlength{\tabcolsep}{2.5pt}

  \begin{tabular}{c l c c c c c c c c} 
      \toprule[0.5pt]
      \multirow{2}{*}{\textbf{Scenario}} & 
      \multirow{2}{*}{\textbf{Method}} & 
      \multicolumn{4}{c}{\textbf{Time (s)}} & 
      \multicolumn{4}{c}{\textbf{Distance (m)}} \\

      & & \textbf{Min} & \textbf{Max} & \textbf{Avg} & \textbf{Std} &
        \textbf{Min} & \textbf{Max} & \textbf{Avg} & \textbf{Std} \\

      \midrule[0.5pt]
      \multirow{4}{*}{\textbf{Office1}} 
                & Greedy      & 109.5  & 149.2 & 133.6          & 10.9 & 166.2 & 245.8 & 216.4          & 21.0 \\
                & FUEL        & 117.1  & 145.6 & 127.3          & 8.05 & 177.2 & 223.1 & 197.6          & 12.0 \\
                & RACER       & 108.3  & 128.3 & 115.6          & 5.54 & 172.6 & 205.5 & 187.1          & 9.60 \\
                & Proposed    & 94.4   & 107.5 & \textbf{100.9} & 3.97 & 151.7 & 176.7 & \textbf{164.2} & 7.22 \\
      \midrule[0.5pt]
      \multirow{4}{*}{\textbf{Office2}} 
                & Greedy      & 108.7  & 126.7 & 115.7          & 5.30 & 167.1 & 201.1 & 181.2          & 9.25 \\
                & FUEL        & 106.5  & 131.7 & 112.6          & 6.23 & 164.6 & 198.4 & 175.1          & 8.93 \\
                & RACER       & 102.5  & 108.6 & 105.1          & 2.02 & 158.8 & 177.6 & 166.8          & 5.75 \\
                & Proposed    & 94.3   & 105.9 & \textbf{100.4} & 3.24 & 138.5 & 169.4 & \textbf{161.3} & 8.80 \\
      \midrule[0.5pt]
      \multirow{4}{*}{\textbf{Office3}} 
                & Greedy      & 132.1  & 158.6 & 142.2          & 8.32 & 213.8 & 253.3 & 232.0          & 13.9 \\
                & FUEL        & 132.3  & 145.7 & 138.1          & 4.50 & 207.2 & 242.5 & 221.2          & 9.98 \\
                & RACER       & 128.7  & 142.7 & 136.1          & 4.63 & 194.7 & 223.1 & 212.1          & 8.68 \\
                & Proposed    & 119.0  & 134.5 & \textbf{126.7} & 4.83 & 190.8 & 214.2 & \textbf{203.5} & 8.30 \\
      \midrule[0.5pt]
      \multirow{4}{*}{\textbf{Pillar}}  
                & Greedy      & 137.2  & 164.6 & 151.6          & 8.68 & 199.5 & 260.1 & 228.3          & 16.1 \\
                & FUEL        & 133.8  & 151.6 & 143.2          & 5.37 & 192.5 & 220.0 & 205.8          & 7.64 \\
                & RACER       & 100.3  & 115.9 & 107.1          & 4.30 & 142.4 & 165.8 & 156.2          & 5.96 \\
                & Proposed    & 99.0   & 115.0 & \textbf{106.6} & 3.93 & 137.9 & 163.9 & \textbf{154.1} & 6.97 \\
      \bottomrule[0.5pt]
  \end{tabular}
\end{table}

\begin{figure}
  \centering
  \begin{subfigure}{0.49\linewidth} 
    \includegraphics[width=\linewidth,keepaspectratio]{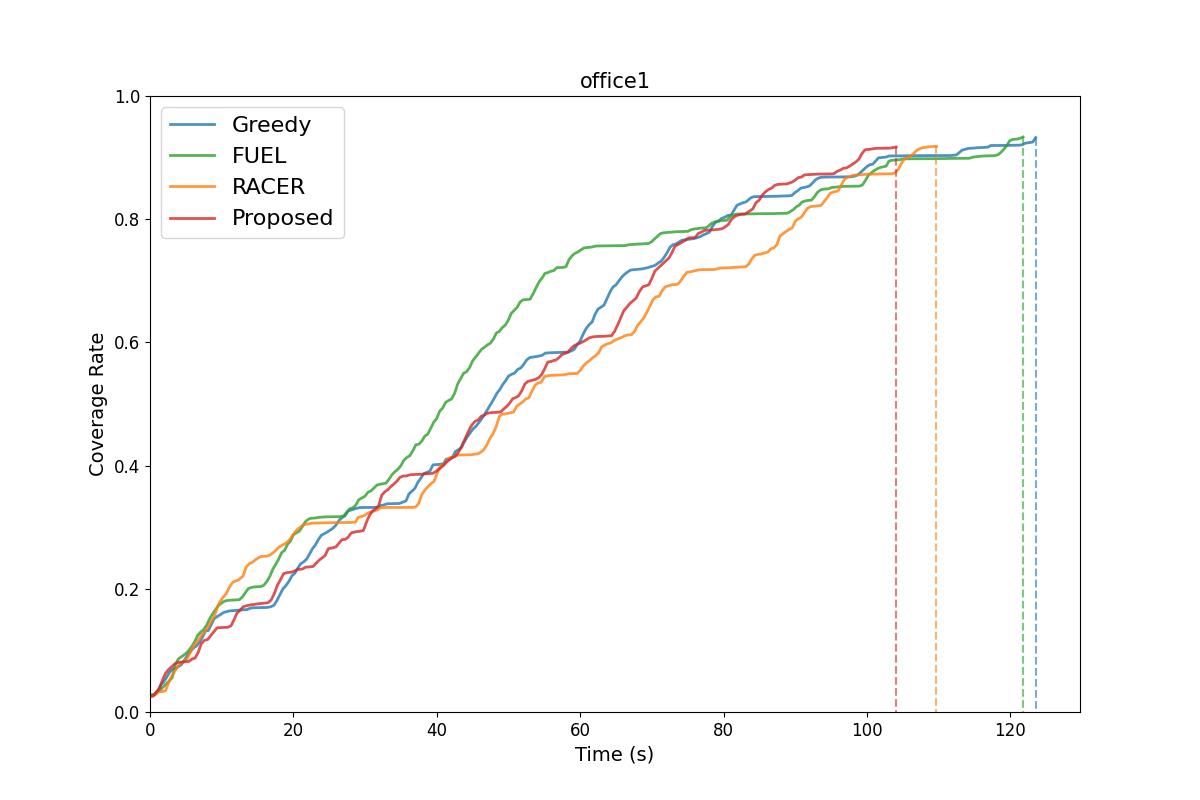}
    \caption{Office1}
    \label{office1_curve}
  \end{subfigure}
  \hfill 
  \begin{subfigure}{0.49\linewidth} 
    \includegraphics[width=\linewidth,keepaspectratio]{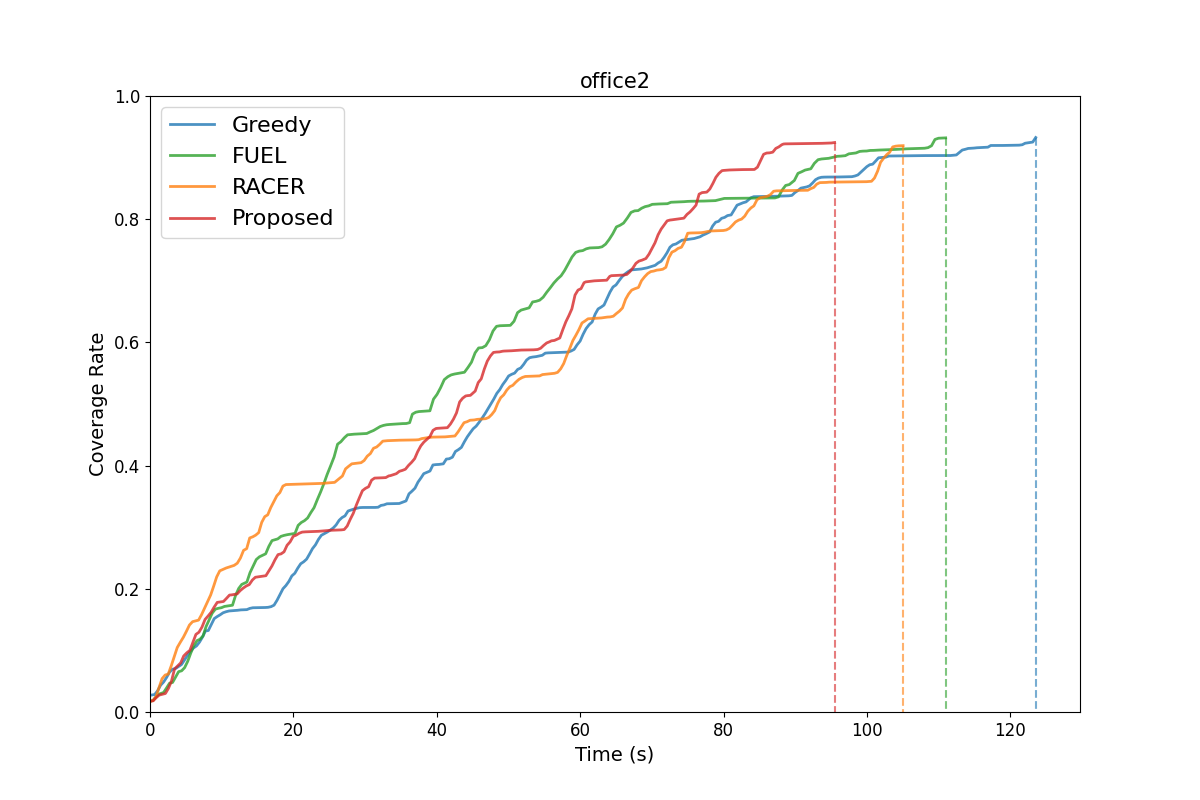}
    \caption{Office2}
    \label{office2_curve}
  \end{subfigure}

  \vspace{0.5cm} 
  \begin{subfigure}{0.49\linewidth} 
    \includegraphics[width=\linewidth,keepaspectratio]{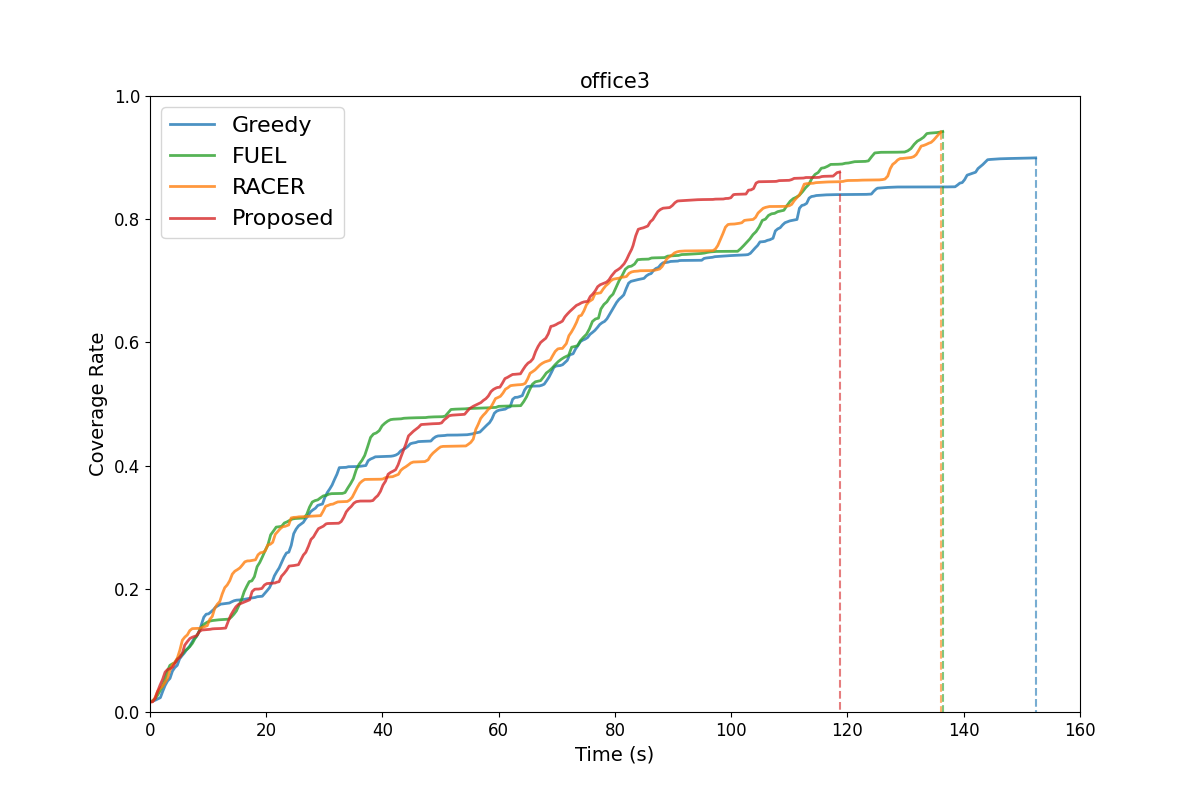}
    \caption{Office3}
    \label{office3_curve}
  \end{subfigure}
  \hfill
  \begin{subfigure}{0.49\linewidth} 
    \includegraphics[width=\linewidth,keepaspectratio]{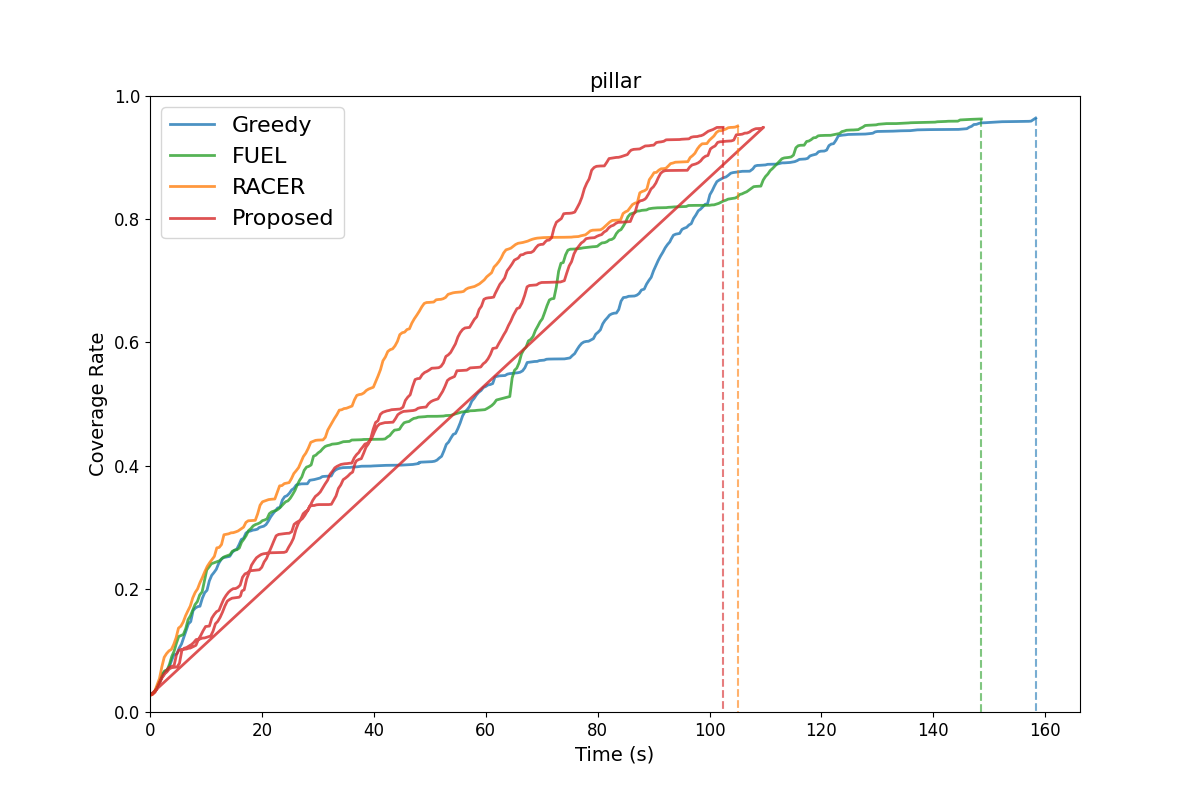}
    \caption{Pillar Forest}
    \label{pillar_curve}
  \end{subfigure}

  \caption{The exploration processes of four methods in the simulations.}
  \label{fig:curve}
\end{figure}

\subsection{Configuration}
In the simulations, the dynamic limits of quadrotors are set as max linear velocity $v_{m}$ = $2.0 \ m/s$, 
max linear acceleration $a_{m}$ = $3.0 \ m/s^2$, max angular velocity $\dot \xi_{m}$ = $1.57 \ rad/s$, 
and max angular acceleration $\ddot \xi_{m}$ = $1.57 \ rad/s^2$. 
The quadrotors acquires the perception data from the environment by using a depth camera with sensor FoV 
of $[80 \times 60] \ deg$ and sensing depth of $5.0 \ m$.

\subsection{Simulation Results and Analysis}
Each method with the same configuration is tested in each scenario 12 times, 
obtaining the corresponding exploration time and flight distance..
Additionally, we provide the curve graphs of the relationship between exploration time and coverage rate in four scenarios.
The detailed reuslts are shown in Table II and Fig. 5.

\textbf{1) Office Room}: 
The three office rooms are complex indoor maps. As shown in Fig. 4, the proposed method follows a spiral-filling path 
to explore the unknown environments by explicitly defining each corner division as the target region. 
Table II demonstrates that the proposed method can improve the efficiency by 5\%-15\% compared to the other three methods 
regarding exploration time and flight distance.
Fig. 5 also shows that the proposed method first completes the exploration by visiting all frontier clusters in the office rooms.

\textbf{2) Pillar Forest}: 
The pillar forest is a cluttered outdoor map. As shown in Fig. 4, the proposed method also can move towards each 
corner of the map and cover each region as early as possible.
Table II demonstrates that the proposed method outperforms Greedy and FUEL by 34\%-42\%, which significantly reduces 
the total time and flight distance for exploration.
Meanwhile, it catches up the performance of RACER which as the mainstream method considers the coverage path as the guidance.
Fig. 5 shows that the proposed method can maintain stable linear velocity with the least time to complete the 
exploration task in the pillar forest.

%
%

\section{Conclusion}
In this paper, an efficient autonomous exploration method based on frontier and space division is proposed. 
The proposed method first divides the entire exploration space into several uniform divisions with dynamically updated data.
Then, it explicitly defines the next division from coverage path planning as the target region for exploration path planning 
to get the best next viewpoint.
Finally, our method is validated in four complex and cluttered simulation maps with three classic and mainstream methods, 
and it can significantly improve the exploration efficiency by 5\%-15\% in most scenarios.


%
%


\begin{thebibliography} {00}
\bibitem{1} A. Bircher, M. Kamel, et al, "Receding horizon "next-best-view" planner for 3d exploration," In 2016 IEEE international conference on robotics and automation (ICRA), 2016.
\bibitem{2} C. Witting, M. Fehr, et al, "History-aware autonomous exploration in confined environments using mavs," In 2018 IEEE/RSJ International Conference on Intelligent Robots and Systems (IROS), 2018.
\bibitem{3} T. Dang, F. Mascarich, et al, "Graph-based path planning for autonomous robotic exploration in subterranean environments," In 2019 IEEE/RSJ International Conference on Intelligent Robots and Systems (IROS), 2019.
\bibitem{4} M. Dharmadhikari, T. Dang, et al, "Motion primitives-based path planning for fast and agile exploration using aerial robots," In 2020 IEEE International Conference on Robotics and Automation (ICRA), 2020.
\bibitem{5} B. Yamauchi, "A frontier-based approach for autonomous exploration," In Proceedings 1997 IEEE International Symposium on Computational Intelligence in Robotics and Automation CIRA'97.'Towards New Computational Principles for Robotics and Automation, 1997.
\bibitem{6} B. Yamauchi, "Frontier-based exploration using multiple robots," In Proceedings of the second international conference on Autonomous agents, 1998.
\bibitem{7} P. Senarathne, D. Wang, "Towards autonomous 3d exploration using surface frontiers," In 2016 IEEE International Symposium on Safety, Security, and Rescue Robotics (SSRR), 2016.
\bibitem{8} T. Cieslewski, et al, "Rapid exploration with multi-rotors: A frontier selection method for high speed flight," In 2017 IEEE/RSJ International Conference on Intelligent Robots and Systems (IROS), 2017.
\bibitem{9} W. Gao, M. Booker, et al, "An improved frontier-based approach for autonomous exploration," In 2018 15th International Conference on Control, Automation, Robotics and Vision (ICARCV), 2018.
\bibitem{10} S. LaValle, et al, "Rapidly-exploring random trees: A new tool for path planning," 1998.
\bibitem{11} K. M. Wurm, A. Hornung, et al, "Octomap: A probabilistic, flexible, and compact 3d map representation for robotic systems," In 2010 IEEE international conference on robotics and automation (ICRA), 2010.
\bibitem{12} M. Selin, M. Tiger, et al, "Efficient autonomous exploration planning of large-scale 3-d environments," IEEE Robotics and Automation Letters, 2019.
\bibitem{13} C. Cao, H. Zhu, et al, "Tare: A hierarchical framework for efficiently exploring complex 3d environments." In Robotics: Science and Systems, 2021.  
\bibitem{14} C. Cao, H. Zhu, et al, "Exploring large and complex environments fast and efficiently," In 2021 IEEE International Conference on Robotics and Automation (ICRA), 2021.
\bibitem{15} H. Zhu, C. Cao, et al, "DSVP: Dual-Stage Viewpoint Planner for Rapid Exploration by  Dynamic Expansion," In 2021 IEEE/RSJ International Conference on Intelligent Robots and Systems (IROS), 2021.
\bibitem{16} B. Zhou, Y. Zhang, et al, "FUEL: Fast uav exploration using incremental frontier structure and hierarchical planning," IEEE Robotics and Automation Letters, 2021.
\bibitem{17} B. Zhou, H. Xu, et al, "RACER: Rapid Collaborative Exploration With a Decentralized Multi-UAV System," IEEE Transactions on Robotics, 2023.
\bibitem{18} B. Tang, Y. Ren, et al, "Bubble Explorer: Fast UAV Exploration in Large-Scale and Cluttered 3D-Environments using Occlusion-Free Spheres," 2023 IEEE/RSJ International Conference on Intelligent Robots and Systems (IROS), 2023.
\bibitem{19} J. Yu, H. Shen, et al, "ECHO: An Efficient Heuristic Viewpoint Determination Method on Frontier-Based Autonomous Exploration for Quadrotors," IEEE Robotics and Automation Letters, 2023.
\bibitem{20} Y. Zhao, L. Yan, et al, "Autonomous exploration method for fast unknown environment mapping by using uav equipped with limited fov sensor," IEEE Transactions on Industrial Electronics, 2023.
\bibitem{21} B. Zhou, F. Gao, et al, "Robust and efficient quadrotor trajectory generation for fast autonomous flight," IEEE Robotics and Automation Letters, 2019.
\bibitem{22} E. Galceran and M. Carreras, "A survey on coverage path planning for robotics," Robotics And Autonomous Systems, 2013.
\bibitem{23} E. Gonzalez, O. Alvarez, et al, "BSA: A complete coverage algorithm," In 2005 IEEE International Conference on Robotics and Automation (ICRA), 2005.
\bibitem{24} S. Lin and B. Kernighan, "An effective heuristic algorithm for the traveling-salesman problem," Operations research, 21(2):498-516, 1973.
\end{thebibliography}
\end{document}